\documentclass[letterpaper, 10 pt, journal, twoside]{IEEEtran}
\usepackage{amsmath,amsfonts}
\usepackage{algorithmic}
\usepackage{algorithm}
\usepackage{array}
\usepackage[caption=false,font=normalsize,labelfont=sf,textfont=sf]{subfig}
\usepackage{textcomp}
\usepackage{stfloats}
\usepackage{url}
\usepackage{verbatim}
\usepackage{graphicx}
\usepackage{cite}
\usepackage{graphics} %
\usepackage{epsfig} %
\usepackage{anyfontsize}
\usepackage{multirow}
\usepackage{colortbl}
\usepackage[table]{xcolor}
\usepackage{booktabs}   %
\usepackage{makecell}   %
\usepackage{amssymb}
\usepackage{bm}
\usepackage{pifont}%
\usepackage[dvipsnames]{xcolor}
\usepackage{xspace}
\usepackage{hyperref}
\newcommand{\cmark}{\ding{51}}%

\usepackage{cleveref}
\crefname{section}{Sec.}{Secs.}
\Crefname{section}{Section}{Sections}
\crefname{table}{Tab.}{Tabs.}
\Crefname{table}{Table}{Tables}
\crefname{figure}{Fig.}{Figs.}
\Crefname{figure}{Figure}{Figures}
\usepackage{microtype}

\newcommand{\myparagraph}[1]{\vspace{0.08cm}\noindent\textbf{#1}.\ }

\newcommand{\method}{SAGE\xspace}
\newcommand{\hypnote}{$^\S$ pretrained on Hypersim}

\begin{document}

\markboth{IEEE Robotics and Automation Letters. Preprint Version. Accepted November, 2026}
{Dogru \MakeLowercase{\textit{et al.}}: SAGE: A Few-Shot Adaptive Model for Semantic-Geometric Scene Understanding}

\author{Arda Eren Dogru$^{*,2}$, Gabriele Rosi$^{*,1,2}$, Fabio Cermelli$^{2}$, and Carlo Masone$^{1,2}$%
  \thanks{*Arda Eren Dogru and Gabriele Rosi contributed equally to this work (corresponding author:
  Gabriele Rosi, {\tt\footnotesize gabriele.rosi@polito.it})} %
  \thanks{$^{1}$Politecnico di Torino, Turin, Italy
  {\tt\footnotesize first.last@polito.it}}%
  \thanks{$^{2}$FocoosAI, Turin, Italy
  {\tt\footnotesize first.last@focoos.ai}}%
}

\title{SAGE: A Few-Shot Adaptive Model for Semantic-Geometric Scene Understanding}

\maketitle

\begin{abstract}
  Autonomous robots require real-time, multi-task
  scene understanding from raw sensor data, yet existing models demand large annotated datasets and full retraining whenever the deployment environment changes.
  We introduce a new few-shot multi-task scene understanding setting in which a single model is adapted to a new environment from a handful of annotated images, and propose \method, a few-shot adaptive model designed for this setting.
  \method jointly predicts semantic segmentation, depth, and surface normals from a single RGB image through a shared query-based architecture with task-specific decoding heads and the segmentation head classifying queries against CLIP text embeddings of the target classes.
  The model is first pre-trained on Hypersim, a large-scale photorealistic synthetic dataset, to acquire a general semantic-geometric representation, and then adapted to a target environment efficiently via LoRA, updating only a small subset of weights while preserving the jointly learned representations.
  Experiments on NYU Depth v2, Cityscapes, DIODE, KITTI and VKITTI2 show that \method adapts across all three tasks with as few as 24 annotated images, matching or surpassing state-of-the-art methods trained with substantially more data. Code is available at \href{https://ardaerendogru.github.io/SAGE}{https://ardaerendogru.github.io/SAGE}.
\end{abstract}


\section{INTRODUCTION}
\label{sec:intro}

\IEEEPARstart{I}{n} order to operate autonomously, robots deployed in dynamic and unstructured environments must build online a rich and multi-faceted model of their surroundings. At a minimum level, a robot tasked to navigate and manipulate items must infer \emph{what} objects are present in the scene, \emph{where} they are located in 3D, and \emph{how} their surfaces are oriented (for grasping).
This kind of composite understanding naturally lends itself to a multi-task learning (MTL) formulation, where a single model performs multiple predictions at once:
\emph{semantic segmentation}, to assign a class label to every pixel; \emph{depth estimation}, to recover the metric distance from the camera to each scene point; and \emph{surface normal estimation}, to determine the orientation of surfaces.

\begin{figure}[t]
  \centering
  \includegraphics[width=\linewidth]{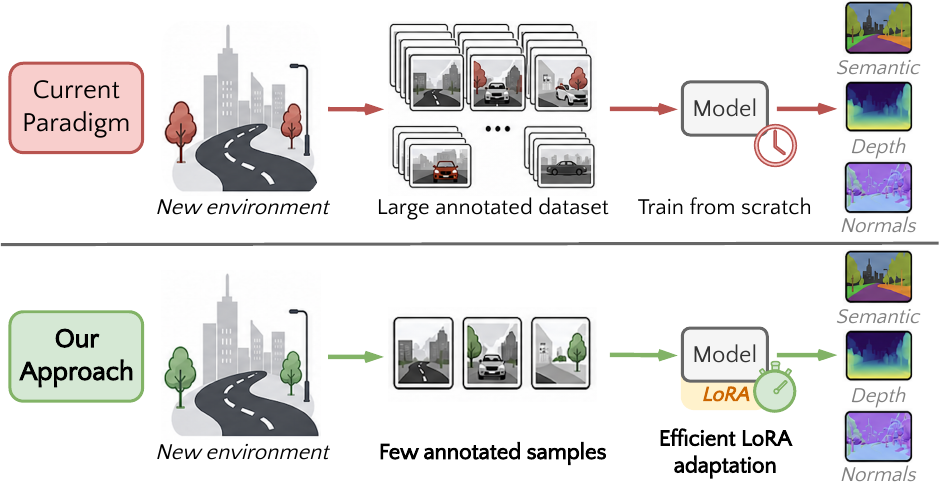}
  \caption{Current multi-task pipelines demand large annotated datasets and full retraining from scratch to jointly predict segmentation, depth, and normals. \method  adapts to a new environment via LoRA fine-tuning from a handful of annotated samples, enabling efficient single-model inference.}
  \label{fig:teaser}
\end{figure}

Existing approaches for multi-task scene understanding \cite{taghavi2024swinmtl,wang2025mtsam,lopes2023densemtl,bhattacharjee2023vision,gao2019nddr,misra2016cross,liu2019end} face a critical barrier: \emph{they require large amounts of densely annotated training data, and must be retrained from scratch whenever the deployment conditions change.} The prohibitive economical and temporal cost of acquiring pixel-level labels for segmentation, depth, and surface normals predictions, makes these approaches unsuitable for robotics applications where environments change frequently (e.g., a mobile manipulator may be redeployed across multiple rooms, buildings, or outdoor settings).
A better alternative, inspired by modern foundation models, is to decouple the acquisition of a broad visual-task knowledge, by pre-training on diverse and multi-task visual data, from environment-specific adaptation.
A method of this sort should have two key characteristics:
(i) an \textit{architecture} that enables shared reasoning across related semantic and geometric tasks while preserving task-specific prediction quality and avoiding model bloat (e.g., separate task-specific models or repeated inference);
(ii) a \textit{training strategy} that learns general multi-task scene representations (\textit{pre-training}) and adapts them efficiently to new environments using only a small number of annotated examples, while preserving joint reasoning across segmentation, depth, and surface normals (\textit{adaptation}).
In this paper we introduce \method, a few-shot adaptive model for \textbf{S}em\textbf{A}ntic-\textbf{GE}ometric scene understanding with these characteristics (\cref{fig:teaser}).

\IEEEpubidadjcol

\method's \textit{architecture} is inspired by the Encoder-only Mask Transformer (EoMT)~\cite{kerssies2025eomt}, which demonstrated that a pre-trained ViT encoder \cite{oquab2023dinov2} with a lightweight head can be repurposed for segmentation tasks by injecting learnable queries directly into its final transformer layers with image tokens.
We extend this idea to multi-task learning by i) introducing task-specific heads to generate separate  predictions for semantics, depth, and normals, while ii) retaining the learnable queries as a shared basis across all tasks.
The shared encoder-query representation provides an inductive bias for exchanging information across related semantic and geometric tasks, while the separate heads allow each prediction to conform to a specific output structure.

\method's \textit{training strategy} first learns a general semantic-geometric representation through multi-task pre-training. Inspired by the recent advancements in zero-shot depth estimation models \cite{yang2024depth,yang2024depthv2,lin2025depth,ke2024repurposing}, we pre-train \method on a synthetic, photorealistic dataset with pixel-perfect annotations. Then, this foundational pre-trained model is adapted to the target deployment environment via i) parameter-efficient fine-tuning (PEFT) of the ViT backbone, and ii) updating the queries and task heads.
The key intuition is that pre-training instills strong semantic and geometric scene understanding as well as knowledge of cross-task dependencies, enabling efficient adaptation even from few examples.

To evaluate \method, we introduce a new few-shot adaptation setting for multi-task scene understanding, where a model must be transferred to a different environment using only a handful of annotated images rather than an expensive large dataset.
This setting directly targets the robotics reality of changing deployment conditions on-the-fly, and asks whether a single model can preserve joint reasoning over semantics and geometry while adapting rapidly to new domains.
Evaluation according to this protocol is carried out on five challenging and diverse benchmarks, including both real-world and synthetic datasets.
The results show that even with just 24 annotated images, \method adapts effectively across all three tasks and remains comparable  or better than state-of-the-art methods trained with substantially more data, including a DINOv2~\cite{oquab2023dinov2} MTL baseline under the same few-shot protocol.

Summarizing, in this work we contribute:
\begin{itemize}
\item SAGE, a novel model for multi task scene understanding, with the following characteristics:
\begin{itemize}
\item a query-based multi-task \textit{architecture} that unifies semantic segmentation, depth estimation, and surface normal prediction in a single forward pass, with three task-specific heads operating on shared encoder-query representations;
\item a \textit{training strategy} that provides a strong pre-training on a large synthetic dataset, which can be efficiently adapted to a new environment via LoRA with only a small number of annotated samples.
\end{itemize}
\item a new few-shot multi-task scene understanding setting and benchmark, in which a single model is adapted to a new environment using a handful of annotated images.
\end{itemize}

\begin{figure*}[!ht]
  \centering
  \includegraphics[width=1\linewidth]{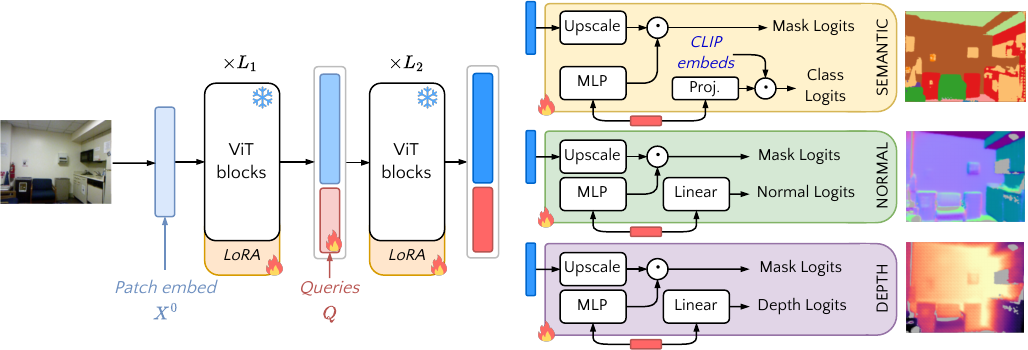}
  \caption{\method overview. During adaptation, a frozen ViT backbone processes the input image through two groups of transformer blocks ($L_1$ and $L_2$), each adapted via lightweight LoRA modules. Learnable task queries $Q$ are injected between the two stages and updated end-to-end. Three task-specific heads decode the resulting query-conditioned features into semantic segmentation masks and class logits (leveraging CLIP embeddings for classification), surface normal maps, and depth maps. During pre-training the entire architecture is trained end-to-end.}
  \label{fig:method}
\end{figure*}

\section{RELATED WORKS}
\label{sec:related}

\myparagraph{Multi-task scene understanding}
Dense multi-task learning (MTL) aims to exploit correlations among pixel-level tasks through shared representations that retain the task-specific cues needed for each prediction. Earlier CNN- and attention-based dense MTL methods introduced task-specific feature exchange or attention mechanisms \cite{misra2016cross,liu2019end,gao2019nddr,lopes2023densemtl}.
More recent transformer-based methods model task interactions through global attention \cite{ye2022invpt}, prompts~\cite{ye2023taskprompter}, or adapters~\cite{bhattacharjee2023vision}.
Most notable among recent models, SwinMTL~\cite{taghavi2024swinmtl} uses a shared Swin-based encoder-decoder for joint semantic segmentation and depth estimation, while MTSAM~\cite{wang2025mtsam} modifies SAM~\cite{Kirillov2023sam} for multi-task dense prediction and fine-tunes its encoder with tensorized low-rank adaptation. Together, these works show that dense semantic and geometric tasks can benefit from shared representations, but they are designed and evaluated under the assumption of having large amounts of labeled data from the target environment.
Conversely, \method targets few-shot adaptation to new environments, where a single semantic-geometric model must be specialized from very limited annotated samples.

\myparagraph{Query-based dense prediction}
Query and mask-based architectures have become a prominent alternative to per-pixel classification in segmentation. Recent works~\cite{cheng2021per,cheng2022masked,rosi2024revenge,cavagnero2024pem} have re-framed segmentation as mask classification, where a set of learned queries predicts regions and their labels.
Closest to our task formulation, PolyMaX~\cite{yang2024polymax} generalizes this cluster-prediction paradigm beyond segmentation to dense tasks requiring continuous outputs, including depth and surface normals. EoMT~\cite{kerssies2025eomt} then shows that a pre-trained ViT can perform segmentation with an encoder-only design by injecting learnable segmentation queries directly into the transformer, avoiding heavy pixel and transformer decoders. \method builds on this encoder-only query principle, but extends it from segmentation to joint semantic-geometric prediction, using the shared queries as basis of a general representation that can be efficiently adapted to new environments.

\myparagraph{Vision foundation models for dense predictions}
When dense annotations are scarce, methods increasingly rely on robust visual and geometric priors. DINOv2~\cite{oquab2023dinov2} provides transferable self-supervised ViT features effective for pixel-level tasks. For monocular geometry, Depth Anything~\cite{yang2024depth,yang2024depthv2} scales depth learning using large unlabeled collections, synthetic data, and pseudo-labeling; Marigold~\cite{ke2024repurposing} repurposes generative diffusion priors for affine-invariant depth; and Metric3D v2~\cite{hu2024metric3dv2} extends to zero-shot metric depth and surface normals. Synthetic and 3D-derived supervision also supports dense pretraining, as seen in Omnidata~\cite{eftekhar2021omnidata} and Hypersim~\cite{roberts2021hypersim}. While these models and datasets offer strong priors, they do not define a single few-shot model jointly adapted for semantics, depth, and normals. \method instead pretrains one architecture for these three tasks, preserving this joint representation during target-domain adaptation.

\myparagraph{Few-shot and parameter-efficient adaptation}
Label-efficient dense prediction typically focuses on task-specific settings. Few-shot segmentation relies on prototypes or hypercorrelations (PANet~\cite{wang2019panet}, HSNet~\cite{min2021hsnet}), whereas self-supervised depth leverages geometric image-formation losses \cite{godard2019monodepth2}. More broadly, Taskonomy~\cite{zamir2018taskonomy} exploits cross-task transfer structures, while VTM~\cite{kim2023vtm} tackles arbitrary dense tasks via token matching. Parameter-efficient fine-tuning methods like VPT~\cite{jia2022visual}, AdaptFormer~\cite{chen2022adaptformer}, and LoRA~\cite{hu2022lora} reduce adaptation costs, with MTLoRA~\cite{agiza2024mtlora} and MTSAM~\cite{wang2025mtsam} extending low-rank adaptation to multi-task prediction. In contrast, \method applies LoRA for few-shot adaptation following multi-task pretraining. By updating only lightweight adapters, queries, and task heads, \method preserves a unified semantic-geometric representation across all outputs.

\section{METHOD}
\label{sec:method}
Our goal is to develop a pre-trained model for multi-task scene understanding that, by learning general representations for both semantics and geometry, can then be efficiently adapted to new environments with limited supervision. In this section we first formalize the problem setting, and then we introduce our method, called \method, describing its technical novelties in terms of \textit{architecture} and \textit{training strategy}.

\subsection{Problem definition}
We address multi-task scene understanding in robotics through the joint prediction of three complementary outputs for an input RGB image $I \in \mathbb{R}^{H \times W \times 3}$: a semantic map $S \in \mathbb{R}^{H \times W \times C}$, a depth map $D \in \mathbb{R}^{H \times W}$, and a surface normal map $N \in \mathbb{R}^{H \times W \times 3}$. The semantic output assigns class probabilities at each pixel, the depth output estimates metric distance from the camera, and the normal output predicts a unitary norm 3D orientation vector per pixel. These tasks are closely related in practice: semantic boundaries often coincide with depth discontinuities, surface normals constrain local depth variation, and geometric cues can reduce class ambiguity in texture-poor regions. This motivates a unified multi-task model with shared representations and coordinated predictions.
Beyond joint prediction, we target a limited data regime aligned with realistic deployment:
differently from previous works, we assume to have access to a small annotated target dataset $\mathcal{T} = \{(I_i, S_i, D_i, N_i)\}_{i=1}^{M}$ with $M$ going from thousands to as little as tens of images.
The objective is to train a model $\Phi$ able to jointly predict $S, D, N$ using the $\mathcal{T}$ dataset and with limited training resources.

\subsection{SAGE - Architecture}
Our architecture builds upon EoMT~\cite{kerssies2025eomt}, which reformulated query-based segmentation by eliminating the traditional, computationally expensive decoder and replacing its task-specific contribution with a small set of $K$ learnable queries directly injected into the ViT backbone.
Concretely, the $L$ Transformer blocks of the backbone are split into two phases: the first $L_1$ blocks process only the patch tokens from the input image, building rich visual representations; the remaining $L_2 = L - L_1$ blocks  process the concatenation of the output tokens of the $L_1$-th block and the $K$ learnable queries $\mathcal{Q} \in \mathbb{R}^{K \times d}$, as illustrated in \cref{fig:method}.
Each of the $L_2$ blocks enables the queries to interact both with the visual tokens and with each other thus refining them into region-aware representations.

In \method we extend this structure to MTL by introducing three task-specific heads, with a common structure: each query $\bm{q}_i \in \mathcal{Q}$ is passed through a task-specific mask module (a three-layer MLP with GELU activations) to produce a mask embedding $\bm{\hat{q}}_i$, while the backbone output feature tokens, suitably reshaped as a tensor, are passed through a task-specific upsampling module to obtain $\bm{F} \in \mathbb{R}^{d \times \frac{H}{4} \times \frac{W}{4}}$.
The mask embedding and upscaled features are then combined via a dot product followed by a sigmoid, $\bm{m}_i = \sigma(\bm{\hat{q}}_i^\top \bm{F})$, yielding $K$ soft masks with values in $[0,1]$, one per query.
This general structure is specialized as follows:
\begin{itemize}
  \item \textbf{Semantic segmentation}: Unlike standard mask classification based on a fixed learned classifier, our segmentation head uses a CLIP-based classifier. Given a vocabulary of $C$ class names, their text embeddings are computed once with a frozen CLIP text encoder $\phi_{\text{text}}$ and concatenated with a learned no-object embedding $\bm{e}_{\varnothing}$, yielding $\bm{E} = [\bm{e}_1, \dots, \bm{e}_C, \bm{e}_{\varnothing}] \in \mathbb{R}^{d_{\text{clip}} \times (C+1)}$. Each query $\bm{q}_i$ is projected into the CLIP text space through a learned linear layer $\bm{W} \in \mathbb{R}^{d_{\text{clip}} \times d}$, yielding $\tilde{\bm{q}}_i = \bm{W}\bm{q}_i$. Class logits are computed as scaled cosine similarities:
    \begin{equation}
      \ell_{i,c}
      =
      \exp(s)
      \frac{\tilde{\bm{q}}_i^\top \bm{e}_c}
      {\lVert \tilde{\bm{q}}_i \rVert \lVert \bm{e}_c \rVert},
      \quad c \in \{1, \dots, C, \varnothing\},
    \end{equation}
    where $s$ is a learnable logit-scale parameter.

  \item \textbf{Depth estimation}: For depth estimation, the head predicts a raw per-query scalar $z_i$ through a linear layer. In our metric-depth configuration, $z_i$ is passed through a sigmoid to obtain a normalized value in $[0,1]$, which is then scaled to the metric range $[d_{\min}, d_{\max}]$:
    \begin{equation}
      d_i = d_{\min} + \sigma(z_i)(d_{\max} - d_{\min}).
    \end{equation}

  \item \textbf{Surface normals}: For surface normals, the head predicts a per-query vector $\bm{r}_i \in \mathbb{R}^3$ through a linear layer followed by a \texttt{tanh} activation. The \texttt{tanh} bounds the signed components to $[-1,1]$, matching the natural coordinate range of surface normals; we found this bounded parameterization empirically more stable than directly normalizing unconstrained linear outputs. The resulting vectors are subsequently L2-normalized when composed with the predicted masks into the final spatial normal map, enforcing unit-norm predictions.
\end{itemize}

Each head's own masks turn its per-query predictions into dense maps: for pixel $p$, $D_p = \sum_i m_{i,p}\, d_i / \max(1, \sum_i m_{i,p})$ and $\bm{N}_p = \sum_i m_{i,p}\, \hat{\bm{r}}_i / \lVert \sum_i m_{i,p}\, \hat{\bm{r}}_i \rVert$, with $\hat{\bm{r}}_i$ the L2-normalized per-query normal; the denominators prevent overlapping masks from inflating the depth and enforce unit-norm normals.

The underlying idea of this design is that the shared backbone and query refinement mechanism provide a unified scene representation, whereas each task head provides the necessary specialization and output structure. By keeping the learnable queries shared across all tasks, the model is encouraged to exchange information among related semantic and geometric predictions, leading to a more general semantic-geometric representation.

\subsection{SAGE - Pre-training/Adaptation Strategy}

\myparagraph{Learning Objective}
SAGE is trained with a weighted sum of task-specific losses. For \textit{semantic segmentation}, we adopt the query-based mask classification loss $\mathcal{L}_\text{seg}$ from Mask2Former~\cite{cheng2022masked}, which combines mask binary cross-entropy, Dice, and classification losses after Hungarian matching between predicted queries and ground-truth masks. For \textit{depth estimation}, we use the scale-invariant logarithmic loss $\mathcal{L}_\text{depth}$~\cite{eigen2014depth}. Let $\delta_i = \log d_i - \log \hat{d}_i$ denote the log-depth residual at valid pixel $i \in \Omega$. The loss is
\begin{equation}
  \mathcal{L}_{\text{depth}}
  =
  \frac{1}{|\Omega|}\sum_{i \in \Omega} \delta_i^2
  -
  \lambda_{\text{si}}
  \left(
    \frac{1}{|\Omega|}\sum_{i \in \Omega} \delta_i
  \right)^2 ,
\end{equation}
where $d_i$ and $\hat{d}_i$ are the predicted and ground-truth depths, respectively, and $\Omega$ is the set of valid pixels. For \textit{surface normals}, we employ the cosine similarity loss:
\begin{equation}
  \mathcal{L}_{\text{normal}}
  =
  1 -
  \frac{1}{|\Omega|}
  \sum_{i \in \Omega}
  \langle \bm{n}_i, \hat{\bm{n}}_i \rangle,
\end{equation}
where $\bm{n}_i$ and $\hat{\bm{n}}_i$ are unit-normalized predicted and ground-truth normal vectors. The total multi-task loss is
\begin{equation}
  \mathcal{L}
  =
  \lambda_{\text{seg}}\mathcal{L}_{\text{seg}}
  +
  \lambda_{\text{depth}}\mathcal{L}_{\text{depth}}
  +
  \lambda_{\text{normal}}\mathcal{L}_{\text{normal}},
\end{equation}
where the weights $\lambda_{\cdot}$ balance the contributions of each task.

The total loss $\mathcal{L}$ is optimized in two stages: a pre-training phase on a large synthetic dataset with dense annotations, followed by an adaptation phase on the few labeled samples $\mathcal{T}$ available in the target environment.

\myparagraph{Pre-training}
The pre-training stage aims to learn a semantic-geometric representation that captures useful regularities across the three target tasks before deployment. This is important in the few-shot setting, where the target set $\mathcal{T}$ is typically too small to learn reliable task-specific predictors and cross-task relationships from scratch.
Inspired by recent zero-shot depth estimation models~\cite{yang2024depth,yang2024depthv2,lin2025depth,ke2024repurposing}, which leverage large-scale synthetic data with dense geometric supervision, we pre-train the full SAGE architecture, including the ViT backbone, on Hypersim~\cite{roberts2021hypersim}. This pre-training provides a strong semantic-geometric initialization, from which \method can be efficiently adapted to a new environment using just a few annotated samples.

\myparagraph{Adaptation strategy}
During adaptation, our goal is to specialize the pre-trained semantic-geometric representation to the target environment without overwriting it, which is a realistic risk when only a handful of annotated images are available. To this end, we freeze the base ViT backbone and inject LoRA~\cite{hu2022lora} adapters into its attention projections and feed-forward layers. In the adaptation stage, we optimize only the LoRA parameters, the learnable queries $\mathcal{Q}$, and the task-specific heads on a handful of annotated samples. In our experiments, as few as 24 annotated images are sufficient to adapt \method to a target domain. This parameter-efficient strategy reduces the number of trainable parameters, helping to limit overfitting in low-data regimes while preserving the multi-task representation acquired during pre-training.

\section{EXPERIMENTS}
\label{sec:results}

\subsection{Experimental protocol}
\myparagraph{Training Protocol}
We evaluate \method in a few-shot adaptation setting (\cref{sec:method}): the model is first pretrained on Hypersim~\cite{roberts2021hypersim}, then adapted to each target domain using only a small labeled subset of the target training set. Unless otherwise noted, adaptation updates rank-32 LoRA~\cite{hu2022lora} layers in the ViT attention and MLP, along with the learnable queries and task heads. The backbone is DINOv2 ViT-L~\cite{oquab2023dinov2} with 200 shared queries, and segmentation uses CLIP~\cite{radford2021clip} text embeddings as frozen class prototypes. This procedure keeps most weights fixed: only $39$--$50$M parameters are trained (out of $341$--$353$M total), depending on task count.  %

\begin{table*}[!tbp]
  \centering
  \caption{Results on NYU Depth v2. $^\dagger$ indicates models trained independently for each task; \hypnote.}
  \label{tab:nyu_results}
  \renewcommand{\arraystretch}{1.0}
  \resizebox{\textwidth}{!}{%
    \begin{tabular}{l c c c c c c c c c c}
      \toprule
      \multirow{2}{*}{\textbf{Method}} & \multirow{2}{*}{\textbf{Training Data}} & \multicolumn{2}{c}{\textbf{Segmentation}} & \multicolumn{2}{c}{\textbf{Depth}} & \multicolumn{5}{c}{\textbf{Surface Normals}} \\
      \cmidrule(lr){3-4} \cmidrule(lr){5-6} \cmidrule(lr){7-11}
      & & mIoU $\uparrow$ & P. Acc $\uparrow$ & Abs Err $\downarrow$ & Rel Err $\downarrow$ & Mean $\downarrow$ & Med $\downarrow$ & $11.25^{\circ} \uparrow$ & $22.5^{\circ} \uparrow$ & $30^{\circ} \uparrow$ \\
      \midrule
      {\color{gray}PolyMaX \cite{yang2024polymax}$^\dagger$} & \textcolor{gray}{100\%} & \textcolor{gray}{-} & \textcolor{gray}{-} & \textcolor{gray}{-} & \textcolor{gray}{0.067} & \textcolor{gray}{13.09} & \textcolor{gray}{7.12} & \textcolor{gray}{-} & \textcolor{gray}{-} & \textcolor{gray}{-} \\ \arrayrulecolor{black!20}\midrule
      Cross-Stitch \cite{misra2016cross} & 100\% & 53.46 & 75.49 & 0.380 & 0.156 & 23.01 & 16.33 & 37.01 & 62.42 & 73.02 \\
      MTAN \cite{liu2019end} & 100\% & 54.74 & 75.78 & 0.380 & 0.155 & 22.97 & 16.30 & 36.91 & 62.63 & 73.32 \\
      NDDR-CNN \cite{gao2019nddr} & 100\% & 53.84 & 75.23 & 0.387 & 0.156 & 22.60 & 16.07 & 37.67 & 63.43 & 73.92 \\
      VTAGML \cite{bhattacharjee2023vision} & 100\% & 58.60 & 78.63 & 0.372 & 0.153 & 22.05 & 15.70 & 38.14 & 64.28 & 74.50 \\
      DenseMTL \cite{lopes2023densemtl} & 100\% & 56.65 & 77.68 & 0.357 & 0.139 & 22.03 & 15.87 & 37.25 & 64.67 & 75.47 \\
      SwinMTL \cite{taghavi2024swinmtl} & 100\% & 64.23 & 82.78 & 0.284 & 0.113 & 18.94 & 13.34 & 43.35 & 71.32 & 80.89 \\
      MTSAM \cite{wang2025mtsam} & 100\% & 65.98 & 83.42 & 0.290 & 0.114 & 16.34 & 11.33 & 51.22 & 77.20 & 85.51 \\
      TaskPrompter \cite{ye2023taskprompter} & 100\% & 69.40 & 85.46 & 0.326 & 0.124 & 15.73 & 8.67 & 59.26 & 78.66 & 84.91 \\

      \midrule
      DINOv2 \cite{oquab2023dinov2} & \multirow{3}{*}{\makecell{100\%\\(795 imgs)}} & 73.57 & 88.02 & 0.259 & 0.106 & 15.12 & 8.77 & 59.17 & 79.93 & 86.30 \\
      DINOv2$^\S$ \cite{oquab2023dinov2} & & \underline{73.89} & \underline{88.10} & 0.240 & 0.095 & 14.88 & \underline{8.47} & 60.18 & 80.31 & 86.51 \\
      \textbf{\method} & & \textbf{77.23} & \textbf{89.92} & \textbf{0.179} & \textbf{0.067} & \textbf{12.82} & \textbf{8.44} & \textbf{65.65} & \textbf{83.55} & \textbf{89.02} \\
      \arrayrulecolor{black!20}\midrule\arrayrulecolor{black}
      TaskPrompter \cite{ye2023taskprompter} & \multirow{4}{*}{\makecell{10\%\\(80 imgs)}} & 60.38{\tiny $\pm$0.36} & 79.43{\tiny $\pm$0.58} & 0.464{\tiny $\pm$0.01} & 0.189{\tiny $\pm$0.01} & 20.13{\tiny $\pm$0.11} & 13.18{\tiny $\pm$0.08} & 43.71{\tiny $\pm$0.19} & 69.76{\tiny $\pm$0.38} & 78.55{\tiny $\pm$0.27} \\
      DINOv2 \cite{oquab2023dinov2} & & 63.84{\tiny $\pm$2.52} & 83.03{\tiny $\pm$0.65} & 0.381{\tiny $\pm$0.02} & 0.154{\tiny $\pm$0.01} & 17.65{\tiny $\pm$0.08} & 11.43{\tiny $\pm$0.09} & 49.32{\tiny $\pm$0.32} & 75.82{\tiny $\pm$0.25} & 83.62{\tiny $\pm$0.21} \\
      DINOv2$^\S$ \cite{oquab2023dinov2} & & 66.97{\tiny $\pm$1.49} & 84.44{\tiny $\pm$0.11} & 0.330{\tiny $\pm$0.01} & 0.131{\tiny $\pm$0.00} & 16.57{\tiny $\pm$0.13} & 10.15{\tiny $\pm$0.15} & 54.21{\tiny $\pm$0.48} & 77.88{\tiny $\pm$0.16} & 84.81{\tiny $\pm$0.09} \\
      \textbf{\method} & & 71.56{\tiny $\pm$0.46} & 86.80{\tiny $\pm$0.32} & \underline{0.213{\tiny $\pm$0.01}} & \underline{0.079{\tiny $\pm$0.00}} & \underline{14.46{\tiny $\pm$0.09}} & 9.63{\tiny $\pm$0.19} & \underline{61.96{\tiny $\pm$0.30}} & \underline{80.66{\tiny $\pm$0.15}} & \underline{86.60{\tiny $\pm$0.12}} \\
      \midrule\arrayrulecolor{black}
      TaskPrompter \cite{ye2023taskprompter} & \multirow{4}{*}{\makecell{3\%\\(24 imgs)}} & 47.50{\tiny $\pm$2.28} & 72.46{\tiny $\pm$1.27} & 0.570{\tiny $\pm$0.03} & 0.231{\tiny $\pm$0.02} & 23.70{\tiny $\pm$0.70} & 17.26{\tiny $\pm$0.86} & 33.75{\tiny $\pm$1.58} & 60.64{\tiny $\pm$1.96} & 71.73{\tiny $\pm$1.65} \\
      DINOv2 \cite{oquab2023dinov2} & & 51.72{\tiny $\pm$3.78} & 76.76{\tiny $\pm$1.06} & 0.527{\tiny $\pm$0.02} & 0.218{\tiny $\pm$0.01} & 20.62{\tiny $\pm$0.22} & 14.23{\tiny $\pm$0.11} & 40.13{\tiny $\pm$0.44} & 68.78{\tiny $\pm$0.31} & 78.82{\tiny $\pm$0.39} \\
      DINOv2$^\S$ \cite{oquab2023dinov2} & & 58.63{\tiny $\pm$3.84} & 80.40{\tiny $\pm$0.65} & 0.408{\tiny $\pm$0.02} & 0.161{\tiny $\pm$0.01} & 17.78{\tiny $\pm$0.24} & 11.13{\tiny $\pm$0.24} & 50.47{\tiny $\pm$0.88} & 75.59{\tiny $\pm$0.54} & 83.17{\tiny $\pm$0.38} \\
      \textbf{\method} & & 66.53{\tiny $\pm$1.77} & 83.93{\tiny $\pm$0.94} & 0.264{\tiny $\pm$0.01} & 0.097{\tiny $\pm$0.00} & 15.01{\tiny $\pm$0.14} & 10.12{\tiny $\pm$0.44} & 59.58{\tiny $\pm$0.48} & 79.65{\tiny $\pm$0.30} & 86.04{\tiny $\pm$0.20} \\
      \bottomrule
    \end{tabular}%
  }
\end{table*}

\myparagraph{Datasets}
We evaluate the adaptation protocol across five representative domains encompassing indoor, outdoor, real, and synthetic environments.
NYU Depth v2~\cite{silberman2012indoor} assesses indoor semantic segmentation (13 classes), metric depth, and surface normals.
Cityscapes~\cite{cordts2016cityscapes} benchmarks 7-class urban semantic segmentation and disparity estimation.
DIODE~\cite{vasiljevic2019diode} provides separate indoor and outdoor splits for depth and surface normal evaluation.
VKITTI2~\cite{cabon2020virtual} enables assessment of 14-class driving-scene segmentation and metric depth.
KITTI~\cite{geiger2013kitti} provides an additional real driving benchmark for semantic segmentation and depth, evaluated on the official server.
Note that not all modalities are available across datasets: surface normals are absent from Cityscapes, VKITTI2, and KITTI, and segmentation labels are not provided in DIODE.
We report both full-supervision and scarce-label regimes. Minimal target splits comprise 24 images (NYU), 89 (Cityscapes), 26/51 (DIODE indoor/outdoor), and 57 (VKITTI2). These splits are randomly drawn from the original training sets. Since results depend on the sampled images, each few-shot experiment is repeated with 5 random seeds (i.e., 5 subsets), and we report the mean and standard deviation. Full-data (100\%) settings, the two KITTI test-server results, and ablations are single runs. DINOv2, TaskPrompter, and \method are adapted using the same target subsets and validation/test splits.
Evaluation metrics include mean IoU (mIoU) and pixel accuracy for segmentation, absolute and relative error for depth, and mean/median angular error plus threshold accuracy for surface normals. For Cityscapes, geometric results reflect normalized disparity as in prior works \cite{wang2025mtsam}. For all the tables, $\uparrow$ indicates higher is better and $\downarrow$ indicates lower is better; best and second-best values are \textbf{bold} and \underline{underlined}, respectively.

\myparagraph{Baselines}
For full-supervision MTL references, we report the full-data results from the recent MTSAM benchmark~\cite{wang2025mtsam}, which includes Cross-Stitch~\cite{misra2016cross}, MTAN~\cite{liu2019end}, NDDR-CNN~\cite{gao2019nddr}, VTAGML~\cite{bhattacharjee2023vision}, DenseMTL~\cite{lopes2023densemtl}, SwinMTL~\cite{taghavi2024swinmtl}, MultiLoRA~\cite{wang2023multilora}, and MTSAM~\cite{wang2025mtsam}. These methods are trained with the full labeled target training set and therefore serve as strong full-data references rather than few-shot baselines. As a reference we also report PolyMaX~\cite{yang2024polymax}, a recent model that provides a universal architecture for segmentation, depth, and surface normals. We report the results on depth and surface normals excluding semantic segmentation as it was conducted on 40 classes. However, PolyMaX is not directly comparable to our method because it trains on each task separately and does not provide a single joint model for all three tasks.
Apart from TaskPrompter, we do not re-train prior multi-task architectures such as SwinMTL or MTSAM in the few-shot setting. Instead, we compare \method against their reported full-data results to assess whether a pre-trained semantic-geometric model can be adapted from scarce target supervision while remaining competitive with methods trained using substantially more annotations.
Our DINOv2 baseline follows the official dense-prediction recipe for NYU Depth v2, using a frozen DINOv2 ViT-L backbone with task-specific DPT-style heads trained on each target dataset. For fair comparison, it uses the same target-data budgets and evaluation splits as \method.
We also report a matched variant, DINOv2$^\S$, whose DPT heads are first trained jointly on the three tasks on Hypersim~\cite{roberts2021hypersim}, on the same data as \method, and then adapted to the target dataset; the backbone remains frozen in both stages, as in the original recipe.
\subsection{Comparison with state of the art}

\myparagraph{Indoor scene understanding}
NYU Depth v2 is the main benchmark because it evaluates semantics, metric geometry, and surface orientation on the same real indoor images.
\Cref{tab:nyu_results} reports results for published full-data multi-task baselines, our DINOv2 baselines, TaskPrompter~\cite{ye2023taskprompter}, and \method under matched target-data budgets (80 images and 24 images).
It shows that \method improves both the high-data and low-data regimes.
With only 24 annotated images, \method reaches $66.53$ mIoU, exceeding the fully supervised MTSAM segmentation result, while reducing relative depth error from $0.218$ to $0.097$ over the DINOv2 baseline and raising normal accuracy at $11.25^{\circ}$ from $40.13$ to $59.58$.
At 80 images, the model further closes the gap to full-data adaptation across all three tasks.
Using the full NYU training split, \method obtains the best score in every reported metric, including a $3.66$ mIoU gain over DINOv2 and a $36.8\%$ reduction in relative depth error, while retaining a single joint prediction model.

\myparagraph{Urban driving scenes}
Cityscapes tests whether the representation transfers from synthetic indoor pretraining to real urban scenes with a different label space.
\Cref{tab:cityscapes_results} reports 7-class semantic segmentation and normalized disparity, since Cityscapes does not provide surface normals or direct metric-depth supervision.
We therefore treat this table primarily as an urban semantic-transfer result, with disparity acting as an auxiliary geometric signal rather than a metric-depth claim.

\begin{table}[!tbp]
  \centering
  \caption{Results on Cityscapes. \hypnote.}
  \label{tab:cityscapes_results}
  \setlength{\tabcolsep}{2pt}
  \renewcommand{\arraystretch}{1.0}
  \resizebox{\columnwidth}{!}{%
    \begin{tabular}{l c c c c c}
      \toprule
      \multirow{2}{*}{\textbf{Method}} & \multirow{2}{*}{\textbf{Training Data}} & \multicolumn{2}{c}{\textbf{Segmentation}} & \multicolumn{2}{c}{\textbf{Disparity}} \\
      \cmidrule(lr){3-4} \cmidrule(lr){5-6}
      & & mIoU $\uparrow$ & P. Acc $\uparrow$ & Abs Err $\downarrow$ & Rel Err $\downarrow$ \\
      \midrule
      Cross-Stitch \cite{misra2016cross} & 100\% & 68.01 & 91.29 & 0.014 & 44.42 \\
      MTAN \cite{liu2019end} & 100\% & 68.97 & 91.59 & 0.014 & 43.75 \\
      NDDR-CNN \cite{gao2019nddr} & 100\% & 68.02 & 91.25 & 0.014 & 44.87 \\
      VTAGML \cite{bhattacharjee2023vision} & 100\% & 73.70 & 93.23 & 0.014 & 42.83 \\
      DenseMTL \cite{lopes2023densemtl} & 100\% & 69.75 & 91.45 & 0.015 & 52.14 \\
      SwinMTL \cite{taghavi2024swinmtl} & 100\% & 73.33 & 92.87 & 0.013 & 38.07 \\
      MultiLoRA \cite{wang2023multilora} & 100\% & 87.23 & 96.67 & 0.013 & 31.01 \\
      MTSAM \cite{wang2025mtsam} & 100\% & 87.45 & 96.80 & \underline{0.011} & 33.01 \\
      TaskPrompter \cite{ye2023taskprompter} & 100\% & 83.53 & 95.92 & \textbf{0.010} & 29.134 \\
      \midrule
      DINOv2 \cite{oquab2023dinov2} & \multirow{3}{*}{\makecell{100\%\\(2975 imgs)}} & 87.07 & 96.80 & 0.016 & 37.862 \\
      DINOv2$^\S$ \cite{oquab2023dinov2} & & 86.09 & 96.69 & 0.017 & 59.111 \\
      \textbf{\method} & & \textbf{88.93} & \textbf{97.23} & \textbf{0.010} & \textbf{14.063} \\
      \arrayrulecolor{black!20}\midrule\arrayrulecolor{black}
      TaskPrompter \cite{ye2023taskprompter} & \multirow{4}{*}{\makecell{10\%\\(298 imgs)}} & 77.82{\tiny $\pm$0.13} & 94.30{\tiny $\pm$0.04} & 0.013{\tiny $\pm$0.00} & 64.564{\tiny $\pm$11.19} \\
      DINOv2 \cite{oquab2023dinov2} & & 85.30{\tiny $\pm$0.32} & 96.33{\tiny $\pm$0.07} & 0.017{\tiny $\pm$0.00} & 54.678{\tiny $\pm$1.44} \\
      DINOv2$^\S$ \cite{oquab2023dinov2} & & 85.27{\tiny $\pm$0.08} & 96.34{\tiny $\pm$0.02} & 0.019{\tiny $\pm$0.00} & 60.215{\tiny $\pm$2.33} \\
      \textbf{\method} & & \underline{87.68{\tiny $\pm$0.10}} & \underline{96.82{\tiny $\pm$0.04}} & 0.013{\tiny $\pm$0.00} & \underline{18.415{\tiny $\pm$0.46}} \\
      \arrayrulecolor{black!20}\midrule\arrayrulecolor{black}
      TaskPrompter \cite{ye2023taskprompter} & \multirow{4}{*}{\makecell{3\%\\(89 imgs)}} & 74.10{\tiny $\pm$0.64} & 93.08{\tiny $\pm$0.14} & 0.018{\tiny $\pm$0.00} & 101.222{\tiny $\pm$8.34} \\
      DINOv2 \cite{oquab2023dinov2} & & 83.67{\tiny $\pm$0.48} & 95.77{\tiny $\pm$0.18} & 0.018{\tiny $\pm$0.00} & 57.978{\tiny $\pm$5.54} \\
      DINOv2$^\S$ \cite{oquab2023dinov2} & & 83.42{\tiny $\pm$0.18} & 95.76{\tiny $\pm$0.02} & 0.019{\tiny $\pm$0.00} & 62.296{\tiny $\pm$4.13} \\
      \textbf{\method} & & 86.51{\tiny $\pm$0.18} & 96.43{\tiny $\pm$0.07} & 0.015{\tiny $\pm$0.00} & 31.366{\tiny $\pm$1.00} \\
      \bottomrule
    \end{tabular}%
  }
\end{table}

\method reaches $88.93$ mIoU with the full training split and $87.68$ mIoU with only 10\% of the labels, exceeding the published full-data MTSAM segmentation result in both cases.
Even the 3\% split remains within one mIoU point of MTSAM.
The disparity metrics are also competitive, indicating that the model preserves useful scene geometry while adapting its semantic representation to street scenes.

\myparagraph{Depth and normal adaptation}
DIODE removes segmentation and focuses on geometry transfer across real indoor and outdoor scenes.
\Cref{tab:diode_results} reports depth and surface normal estimation for indoor and outdoor scenes, comparing the original DIODE baseline~\cite{vasiljevic2019diode}, TaskPrompter~\cite{ye2023taskprompter}, DINOv2 baselines, and \method under full and scarce target-data budgets.
The results show that \method improves substantially over DINOv2 in relative depth error and most normal metrics in both scene types.
\begin{table}[!tbp]
  \centering
  \caption{Results on DIODE indoor and outdoor. \hypnote.}
  \label{tab:diode_results}
  \setlength{\tabcolsep}{2pt}
  \renewcommand{\arraystretch}{1.0}
  \resizebox{\columnwidth}{!}{%
    \begin{tabular}{l c c c c c c c c}
      \toprule
      \multirow{2}{*}{\textbf{Method}} & \multirow{2}{*}{\textbf{Training Data}} & \multicolumn{2}{c}{\textbf{Depth}} & \multicolumn{5}{c}{\textbf{Surface Normals}} \\
      \cmidrule(lr){3-4} \cmidrule(lr){5-9}
      & & Abs Err $\downarrow$ & Rel Err $\downarrow$ & Mean $\downarrow$ & Med $\downarrow$ & $11.25^{\circ} \uparrow$ & $22.5^{\circ} \uparrow$ & $30^{\circ} \uparrow$ \\
      \midrule
      \rowcolor{black!8}\multicolumn{9}{l}{\textit{Indoor}} \\
      TaskPrompter \cite{ye2023taskprompter} & \multirow{5}{*}{\makecell{100\%\\(8574 imgs)}} & 1.023 & 0.246 & 16.40 & 11.87 & 46.84 & 83.03 & 88.65 \\
      DIODE \cite{vasiljevic2019diode} & & 1.501 & 0.331 & 32.25 & 27.41 & 24.03 & 45.70 & 56.42 \\
      DINOv2 \cite{oquab2023dinov2} & & 0.823 & 0.348 & 16.94 & 12.86 & 42.96 & 79.35 & 87.52 \\
      DINOv2$^\S$ \cite{oquab2023dinov2} & & 0.715 & 0.268 & 16.04 & 12.05 & 46.18 & 81.28 & 88.93 \\
      \textbf{\method} & & 0.718 & \underline{0.172} & \underline{14.32} & \textbf{8.89} & \textbf{47.56} & \underline{86.65} & \textbf{92.73} \\
      \arrayrulecolor{black!20}\midrule\arrayrulecolor{black}
      TaskPrompter \cite{ye2023taskprompter} & \multirow{4}{*}{\makecell{10\%\\(857 imgs)}} & 1.060{\tiny $\pm$0.04} & 0.269{\tiny $\pm$0.01} & 17.82{\tiny $\pm$0.25} & 12.16{\tiny $\pm$0.30} & 46.09{\tiny $\pm$1.22} & 79.03{\tiny $\pm$0.71} & 86.04{\tiny $\pm$0.43} \\
      DINOv2 \cite{oquab2023dinov2} & & \textbf{0.695{\tiny $\pm$0.03}} & 0.267{\tiny $\pm$0.02} & 17.72{\tiny $\pm$0.51} & 13.32{\tiny $\pm$0.69} & 42.02{\tiny $\pm$2.34} & 75.97{\tiny $\pm$1.57} & 85.79{\tiny $\pm$0.73} \\
      DINOv2$^\S$ \cite{oquab2023dinov2} & & 0.739{\tiny $\pm$0.04} & 0.271{\tiny $\pm$0.02} & 16.71{\tiny $\pm$0.32} & 12.53{\tiny $\pm$0.58} & 44.85{\tiny $\pm$2.15} & 79.13{\tiny $\pm$1.18} & 87.85{\tiny $\pm$0.29} \\
      \textbf{\method} & & \underline{0.705{\tiny $\pm$0.03}} & \textbf{0.168{\tiny $\pm$0.01}} & \textbf{14.30{\tiny $\pm$0.19}} & 9.69{\tiny $\pm$0.33} & \underline{47.41{\tiny $\pm$1.70}} & \textbf{87.87{\tiny $\pm$0.87}} & \underline{92.65{\tiny $\pm$0.22}} \\
      \arrayrulecolor{black!20}\midrule\arrayrulecolor{black}
      TaskPrompter \cite{ye2023taskprompter} & \multirow{4}{*}{\makecell{0.3\%\\(26 imgs)}} & 1.508{\tiny $\pm$0.04} & 0.453{\tiny $\pm$0.06} & 27.50{\tiny $\pm$0.88} & 21.87{\tiny $\pm$1.41} & 25.29{\tiny $\pm$2.30} & 51.26{\tiny $\pm$2.75} & 64.02{\tiny $\pm$2.17} \\
      DINOv2 \cite{oquab2023dinov2} & & 1.065{\tiny $\pm$0.03} & 0.391{\tiny $\pm$0.03} & 23.06{\tiny $\pm$0.85} & 17.45{\tiny $\pm$0.98} & 31.40{\tiny $\pm$1.70} & 62.21{\tiny $\pm$3.05} & 75.11{\tiny $\pm$2.49} \\
      DINOv2$^\S$ \cite{oquab2023dinov2} & & 1.041{\tiny $\pm$0.03} & 0.365{\tiny $\pm$0.04} & 19.66{\tiny $\pm$0.76} & 15.00{\tiny $\pm$0.83} & 37.03{\tiny $\pm$2.03} & 70.64{\tiny $\pm$3.13} & 82.88{\tiny $\pm$1.92} \\
      \textbf{\method} & & 0.947{\tiny $\pm$0.05} & 0.216{\tiny $\pm$0.01} & 15.14{\tiny $\pm$0.25} & \underline{9.15{\tiny $\pm$0.84}} & 46.64{\tiny $\pm$1.52} & 85.80{\tiny $\pm$0.49} & 91.51{\tiny $\pm$0.29} \\
      \midrule
      \rowcolor{black!8}\multicolumn{9}{l}{\textit{Outdoor}} \\
      TaskPrompter \cite{ye2023taskprompter} & \multirow{5}{*}{\makecell{100\%\\(16884 imgs)}} & 3.217 & 0.195 & 18.80 & \underline{12.20} & 46.79 & 73.23 & 80.44 \\
      DIODE \cite{vasiljevic2019diode} & & 5.037 & 0.364 & 31.88 & 24.69 & 30.23 & 49.07 & 58.53 \\
      DINOv2 \cite{oquab2023dinov2} & & 5.975 & 0.438 & 19.34 & 14.24 & 41.29 & 69.56 & 80.17 \\
      DINOv2$^\S$ \cite{oquab2023dinov2} & & 3.024 & 0.219 & 17.92 & \textbf{11.68} & \textbf{48.56} & 74.06 & 81.98 \\
      \textbf{\method} & & \underline{2.698} & \underline{0.167} & \underline{16.02} & 14.54 & 45.37 & \textbf{79.53} & \textbf{87.00} \\
      \arrayrulecolor{black!20}\midrule\arrayrulecolor{black}
      TaskPrompter \cite{ye2023taskprompter} & \multirow{4}{*}{\makecell{10\%\\(1688 imgs)}} & 4.531{\tiny $\pm$0.22} & 0.258{\tiny $\pm$0.02} & 21.03{\tiny $\pm$0.27} & 13.81{\tiny $\pm$0.40} & 42.58{\tiny $\pm$1.27} & 68.34{\tiny $\pm$0.45} & 76.65{\tiny $\pm$0.34} \\
      DINOv2 \cite{oquab2023dinov2} & & 3.964{\tiny $\pm$0.52} & 0.283{\tiny $\pm$0.03} & 19.90{\tiny $\pm$0.54} & 14.52{\tiny $\pm$0.70} & 40.52{\tiny $\pm$1.92} & 68.36{\tiny $\pm$1.75} & 79.14{\tiny $\pm$1.05} \\
      DINOv2$^\S$ \cite{oquab2023dinov2} & & 3.244{\tiny $\pm$0.44} & 0.211{\tiny $\pm$0.02} & 19.65{\tiny $\pm$0.38} & 14.37{\tiny $\pm$0.26} & 40.45{\tiny $\pm$0.53} & 69.54{\tiny $\pm$1.11} & 79.98{\tiny $\pm$0.97} \\
      \textbf{\method} & & \textbf{2.502{\tiny $\pm$0.07}} & \textbf{0.146{\tiny $\pm$0.00}} & \textbf{15.96{\tiny $\pm$0.12}} & 13.98{\tiny $\pm$0.91} & \underline{47.01{\tiny $\pm$0.85}} & \underline{79.52{\tiny $\pm$0.23}} & \underline{86.61{\tiny $\pm$0.15}} \\
      \arrayrulecolor{black!20}\midrule\arrayrulecolor{black}
      TaskPrompter \cite{ye2023taskprompter} & \multirow{4}{*}{\makecell{0.3\%\\(51 imgs)}} & 5.973{\tiny $\pm$0.53} & 0.374{\tiny $\pm$0.02} & 26.81{\tiny $\pm$0.72} & 20.75{\tiny $\pm$1.19} & 31.59{\tiny $\pm$1.52} & 53.04{\tiny $\pm$2.07} & 64.53{\tiny $\pm$1.82} \\
      DINOv2 \cite{oquab2023dinov2} & & 4.355{\tiny $\pm$0.59} & 0.289{\tiny $\pm$0.05} & 22.78{\tiny $\pm$1.08} & 17.24{\tiny $\pm$1.41} & 35.09{\tiny $\pm$1.88} & 61.16{\tiny $\pm$3.40} & 73.18{\tiny $\pm$2.83} \\
      DINOv2$^\S$ \cite{oquab2023dinov2} & & 4.101{\tiny $\pm$0.76} & 0.263{\tiny $\pm$0.03} & 21.16{\tiny $\pm$0.84} & 15.48{\tiny $\pm$0.99} & 38.82{\tiny $\pm$1.80} & 65.32{\tiny $\pm$2.73} & 76.79{\tiny $\pm$1.90} \\
      \textbf{\method} & & 3.578{\tiny $\pm$0.26} & 0.198{\tiny $\pm$0.01} & 17.30{\tiny $\pm$0.27} & 15.60{\tiny $\pm$0.80} & 46.71{\tiny $\pm$0.59} & 76.46{\tiny $\pm$0.90} & 84.34{\tiny $\pm$0.49} \\
      \bottomrule
    \end{tabular}%
  }
\end{table}

On indoor scenes, the 0.3\% split already surpasses the full-data DINOv2 relative depth error ($0.216$ vs.\ $0.348$) and lowers mean normal error from $16.94^{\circ}$ to $15.14^{\circ}$.
On outdoor scenes, \method with only 51 target images also outperforms full-data DINOv2 in absolute and relative depth error, mean normal error, and all normal-threshold accuracies.
The best DIODE outdoor depth results occur at 10\%, suggesting that the pretrained geometry prior regularizes effectively and that additional target data may not help under noisy or heterogeneous depth supervision.

\myparagraph{Dense prediction in VKITTI2}
VKITTI2 provides a complementary driving-domain evaluation with semantic and depth tasks.
\Cref{tab:vkitti_results} reports 14-class segmentation and metric depth.
It shows that \method achieves the best segmentation and depth results at both 100\% and 10\% of the target labels, reducing relative depth error by more than a factor of two compared with DINOv2.
\begin{table}[!tbp]
  \centering
  \caption{Results on VKITTI2. \hypnote.}
  \label{tab:vkitti_results}
  \renewcommand{\arraystretch}{1.0}
  \resizebox{\linewidth}{!}{%
    \begin{tabular}{l c c c c c}
      \toprule
      \multirow{2}{*}{\textbf{Method}} & \multirow{2}{*}{\textbf{Training Data}} & \multicolumn{2}{c}{\textbf{Segmentation}} & \multicolumn{2}{c}{\textbf{Depth}} \\
      \cmidrule(lr){3-4} \cmidrule(lr){5-6}
      & & mIoU $\uparrow$ & P. Acc $\uparrow$ & Abs Err $\downarrow$ & Rel Err $\downarrow$ \\
      \midrule
      TaskPrompter \cite{ye2023taskprompter} & \multirow{4}{*}{\makecell{100\%\\(19134 imgs)}} & 92.20 & 97.82 & \underline{1.535} & 0.057 \\
      DINOv2 \cite{oquab2023dinov2} & & 92.32 & 97.92 & 2.204 & 0.087 \\
      DINOv2$^\S$ \cite{oquab2023dinov2} & & 92.78 & 98.00 & 2.171 & 0.086 \\
      \textbf{\method} & & \textbf{94.08} & \textbf{98.11} & \textbf{1.024} & \textbf{0.037} \\
      \arrayrulecolor{black!20}\midrule\arrayrulecolor{black}
      TaskPrompter \cite{ye2023taskprompter} & \multirow{4}{*}{\makecell{10\%\\(1913 imgs)}} & 84.88{\tiny $\pm$0.17} & 96.49{\tiny $\pm$0.03} & 4.197{\tiny $\pm$0.20} & 0.155{\tiny $\pm$0.01} \\
      DINOv2 \cite{oquab2023dinov2} & & 91.56{\tiny $\pm$0.69} & 97.83{\tiny $\pm$0.06} & 2.162{\tiny $\pm$0.06} & 0.086{\tiny $\pm$0.00} \\
      DINOv2$^\S$ \cite{oquab2023dinov2} & & 92.64{\tiny $\pm$0.31} & 98.00{\tiny $\pm$0.05} & 2.178{\tiny $\pm$0.03} & 0.087{\tiny $\pm$0.00} \\
      \textbf{\method} & & \underline{93.98{\tiny $\pm$0.05}} & \underline{98.10{\tiny $\pm$0.01}} & 1.047{\tiny $\pm$0.01} & \underline{0.039{\tiny $\pm$0.00}} \\
      \arrayrulecolor{black!20}\midrule\arrayrulecolor{black}
      TaskPrompter \cite{ye2023taskprompter} & \multirow{4}{*}{\makecell{0.3\%\\(57 imgs)}} & 68.21{\tiny $\pm$1.18} & 93.97{\tiny $\pm$0.17} & 5.300{\tiny $\pm$0.32} & 0.191{\tiny $\pm$0.01} \\
      DINOv2 \cite{oquab2023dinov2} & & 80.10{\tiny $\pm$3.99} & 96.16{\tiny $\pm$0.39} & 3.135{\tiny $\pm$0.16} & 0.128{\tiny $\pm$0.01} \\
      DINOv2$^\S$ \cite{oquab2023dinov2} & & 80.44{\tiny $\pm$3.52} & 96.25{\tiny $\pm$0.25} & 3.187{\tiny $\pm$0.21} & 0.126{\tiny $\pm$0.01} \\
      \textbf{\method} & & 80.24{\tiny $\pm$1.93} & 96.42{\tiny $\pm$0.16} & 1.878{\tiny $\pm$0.06} & 0.073{\tiny $\pm$0.00} \\
      \bottomrule
    \end{tabular}%
  }
\end{table}

The 0.3\% setting exposes the main failure mode: segmentation becomes sensitive to the extremely small target set.
However, depth predictions remain strong, with relative depth error reduced from $0.128$ to $0.073$ over the corresponding DINOv2 baseline.

\begin{table}[!tbp]
  \centering
  \caption{Results on KITTI, evaluated on the official server.}
  \label{tab:kitti_results}
  \setlength{\tabcolsep}{2pt}
  \renewcommand{\arraystretch}{1.0}
  \resizebox{\linewidth}{!}{%
    \begin{tabular}{l c c c c c c c}
      \toprule
      \multirow{2}{*}{\textbf{Method}} & \multirow{2}{*}{\textbf{Training Data}} & \multicolumn{2}{c}{\textbf{Segmentation}} & \multicolumn{4}{c}{\textbf{Depth}} \\
      \cmidrule(lr){3-4} \cmidrule(lr){5-8}
      & & IoU cls $\uparrow$ & IoU cat $\uparrow$ & SiLog $\downarrow$ & sqErrRel $\downarrow$ & absErrRel $\downarrow$ & iRMSE $\downarrow$ \\
      \midrule
      \textbf{\method} & \makecell{100\%\\(200 frames)} & \textbf{59.49} & \textbf{78.83} & \textbf{12.74} & \textbf{2.47} & \textbf{11.84} & \textbf{15.19} \\
      \arrayrulecolor{black!20}\midrule\arrayrulecolor{black}
      \textbf{\method} & \makecell{10\%\\(20 frames)} & \underline{43.77} & \underline{72.47} & \underline{15.29} & \underline{4.72} & \underline{15.69} & \underline{19.58} \\
      \bottomrule
    \end{tabular}%
  }
\end{table}

\myparagraph{Official KITTI evaluation}
As an additional real-driving benchmark, we evaluate \method on KITTI~\cite{geiger2013kitti} using the official evaluation server.
\Cref{tab:kitti_results} reports semantic segmentation and depth at full (200) and scarce (20) frame budgets; the official test sets contain 200 frames for segmentation and 500 for depth.
Even with only 10\% of the training frames, \method retains $43.77$ class IoU and $72.47$ category IoU for segmentation together with a $15.29$ SiLog depth error, indicating that the adapted semantic-geometric representation generalizes to the held-out official test set of a real driving benchmark under a fixed evaluation protocol.

\subsection{Qualitative results}
\begin{figure}[!tbp]
  \centering
  \includegraphics[width=0.9\columnwidth]{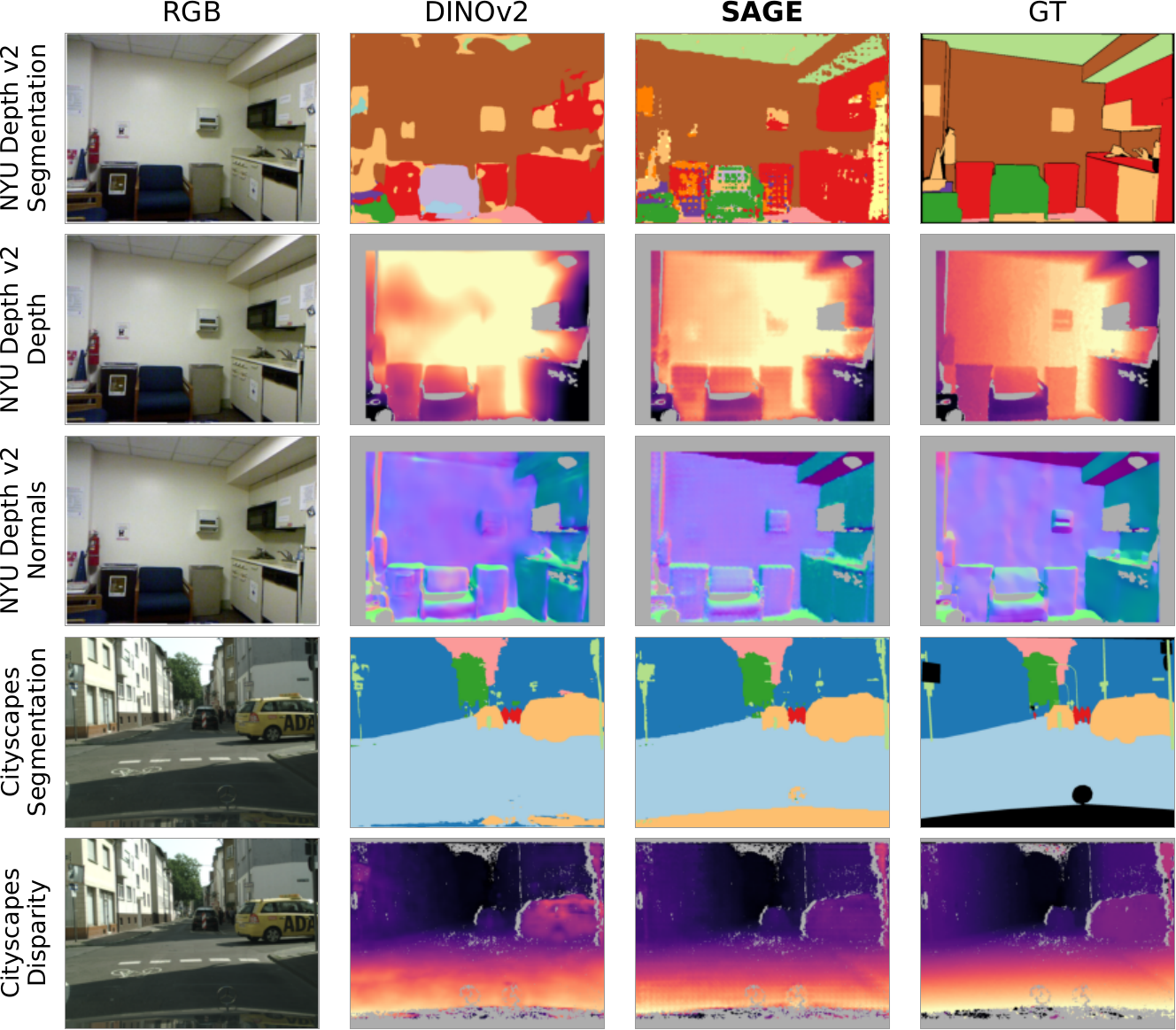}
  \caption{Qualitative comparison: NYU Depth v2 and Cityscapes use 3\% of target labels. Each row shows the RGB input, DINOv2 baseline predictions, \method predictions, and ground truth. %
  }
  \label{fig:qualitative_results}
\end{figure}

\Cref{fig:qualitative_results} complements the quantitative results with representative scarce-label predictions.
Qualitatively, \method produces sharper semantic boundaries and more coherent geometric structure than DINOv2, especially around object discontinuities and large planar surfaces. The Cityscapes disparity panel remains noisier, consistent with its role as an auxiliary geometric signal rather than a metric-depth target.

\subsection{Ablation studies}
\label{sec:ablations}

\myparagraph{Pretraining and parameter-efficient adaptation}
\Cref{tab:ablation} evaluates the 3\% NYU setting and isolates the two components that make scarce-label adaptation work: multi-task synthetic pretraining (P) and LoRA fine-tuning (LFT).
We report one representative metric per task: segmentation mIoU, relative depth error, and normal accuracy at $11.25^{\circ}$.
\begin{table}[!tbp]
  \centering
  \caption{Component ablation on the 3\% NYU Depth v2 split.}
  \label{tab:ablation}

  \renewcommand{\arraystretch}{1.0}
  \resizebox{0.90\columnwidth}{!}{%
    \begin{tabular}{c c c c c c}
      \toprule
      \multicolumn{3}{c}{\textbf{Setup}} & \multicolumn{3}{c}{\textbf{NYU Depth v2} (3\%)} \\
      \cmidrule(lr){1-3} \cmidrule(lr){4-6}
      \textbf{P} & \textbf{LFT} & \textbf{\# Trainable} & mIoU $\uparrow$ & Rel Err $\downarrow$ & $11.25^{\circ}$ $\uparrow$ \\
      \midrule
      \textcolor{gray}{\cmark} &  & \textcolor{gray}{0M} & \textcolor{gray}{45.33} & \textcolor{gray}{0.801} & \textcolor{gray}{60.01} \\
      &  & 340.1M & 46.75 & 0.223 & 41.17 \\
      \cmark &  & 340.1M & \underline{64.38} & \underline{0.159} & \underline{57.09} \\
      & \cmark & 48.3M & 41.76 & 0.209 & 28.84 \\
      \rowcolor{green!8} \cmark & \cmark & 48.3M & \textbf{65.28} & \textbf{0.091} & \textbf{60.31} \\
      \bottomrule
    \end{tabular}%
  }
\end{table}

The zero-shot results (gray row) already yield competitive normal accuracy ($60.01$) and reasonable segmentation ($45.33$ mIoU), demonstrating that the synthetic pretraining captures strong structural priors for surface orientation and class boundaries.
In contrast, zero-shot metric depth suffers from a large relative error ($0.801$), as the absolute depth scale in Hypersim differs from that of NYU Depth v2. The depth min--max range is a dataset-dependent hyperparameter rather than a learned quantity, so adaptation to target-domain supervision is required for accurate metric predictions.
When performing our adaptation, Hypersim pretraining is the dominant source of transfer, improving mIoU from $46.75$ to $64.38$ and normal accuracy at $11.25^{\circ}$ from $41.17$ to $57.09$ on the 3\% NYU split.
LoRA adaptation alone is not sufficient from this weak initialization, confirming that 24 target images cannot learn the shared semantic-geometric representation from scratch.
The full recipe combines both effects: it obtains the best segmentation, depth, and normal results while reducing the number of trainable parameters from $340.1$M to $48.3$M.

\myparagraph{LoRA design}
\Cref{tab:lora_ablation} analyzes how varying the placement and rank of LoRA adapters impacts performance in the 3\% NYU setting. Here, L1/L2 refer to early and late Vision Transformer blocks, Q to the learnable queries, and H to the mask head MLPs within each task head. For each experiment, only the components listed are updated via LoRA, while the others remain fully trainable.
\begin{table}[!tbp]
  \centering
  \caption{LoRA configuration ablation on the 3\% NYU Depth v2 split.
  $\bullet$~= LoRA adapted; $\circ$~= fully trained.}
  \label{tab:lora_ablation}
  \renewcommand{\arraystretch}{1.0}
  \resizebox{\columnwidth}{!}{%
    \begin{tabular}{c c c c c c c c c}
      \toprule
      \multicolumn{6}{c}{\textbf{LoRA Configuration}} & \multicolumn{3}{c}{\textbf{NYU Depth v2} (3\%)} \\
      \cmidrule(lr){1-6} \cmidrule(lr){7-9}
      \textbf{Rank} & \textbf{L1} & \textbf{L2} & \textbf{Q} & \textbf{H} & \textbf{\# Params} & mIoU $\uparrow$ & Rel Err $\downarrow$ & $11.25^{\circ}$ $\uparrow$ \\
      \midrule
      32 & $\circ$ & $\bullet$ & $\bullet$ & $\bullet$ & 280.7M & 65.00          & 0.121          & \underline{59.99}          \\
      32 & $\bullet$ & $\circ$ & $\bullet$ & $\bullet$ & 87.5M  & \textbf{66.72} & \underline{0.093}          & 59.38          \\
      32 & $\bullet$ & $\bullet$ & $\bullet$ & $\bullet$ & 39.2M  & 62.37          & \textbf{0.091} & 59.95       \\
      32 & $\bullet$ & $\bullet$ & $\bullet$ & $\circ$ & 48.1M  & 64.83          & \textbf{0.091}          & \textbf{60.31} \\
      \rowcolor{green!8} 32 & $\bullet$ & $\bullet$ & $\circ$ & $\circ$ & 48.3M  & \underline{65.28} & \textbf{0.091}       & \textbf{60.31} \\
      64 & $\bullet$ & $\bullet$ & $\circ$ & $\circ$ & 62.1M  & 63.68 &  0.094  &  59.77\\
      \bottomrule
    \end{tabular}%
  }
\end{table}

\Cref{tab:lora_ablation} shows that applying LoRA to early blocks, queries, and heads (L1+Q+H, $87.5$M params) gives the highest mIoU ($66.72$), while full LoRA over all module groups and heads (L1+L2+Q+H, $39.2$M) reaches the lowest depth error ($0.091$), but segmentation drops to $62.37$. The best normal accuracy ($60.31$) is shared by L1+L2+Q ($48.1$M) and L1+L2 ($48.3$M). Overall, we select LoRA on L1 and L2 with fully trainable queries and heads as it offers strong across-task performance and efficiency.

\subsection{Deployment}

\Cref{tab:deployment} evaluates whether the accuracy gains above remain compatible with robotic perception constraints.
All measurements use batch size 1 and FP16 precision.
The table reports parameters, throughput, latency on NVIDIA L40S and RTX 3090 GPUs, memory use on the NYU Depth v2~\cite{silberman2012indoor} dataset.
\begin{table}[!tbp]
  \centering
  \caption{Computational efficiency comparison on NYU Depth v2.}
  \label{tab:deployment}
  \setlength{\tabcolsep}{2pt}
  \renewcommand{\arraystretch}{1.0}
  \resizebox{\columnwidth}{!}{%
    \begin{tabular}{l c c c c c c}
      \toprule
      \multirow{2}{*}{\textbf{Method}} & \multirow{2}{*}{\textbf{Params (M)}} & \multicolumn{2}{c}{\textbf{FPS $\uparrow$}} & \multicolumn{2}{c}{\textbf{Latency (ms) $\downarrow$}} & \multirow{2}{*}{\textbf{Mem (GB) $\downarrow$}} \\
      \cmidrule(lr){3-4} \cmidrule(lr){5-6}
      & & L40S & RTX 3090 & L40S & RTX 3090 & \\
      \midrule
      SwinMTL & 203.29 & \underline{14.73} & \underline{11.22} & \underline{67.87} & \underline{89.08} & \textbf{1.62} \\
      MTSAM & 320.46 & 1.17 & 2.44 & 852.80 & 409.73 & 6.55 \\
      \textbf{\method} & 312.11 & \textbf{24.36} & \textbf{35.02} & \textbf{41.06} & \textbf{28.54} & \underline{1.85} \\
      \bottomrule
    \end{tabular}%
  }
\end{table}

On an NVIDIA L40S, \method reaches $24.36$ FPS at batch size 1, improving over SwinMTL by $1.65\times$ and over MTSAM by more than $20\times$, while also achieving the best NYU segmentation and depth accuracy among these methods (\cref{tab:nyu_results}).
The same conclusion holds on an NVIDIA RTX 3090, where \method reaches $35.02$ FPS with $28.54$ ms latency.
Memory usage remains close to SwinMTL and far below MTSAM.
These results support the central design goal of \method: a single adapted model that jointly predicts semantics and geometry at practical frame rates instead of relying on separate heavy task-specific models.

\section{CONCLUSIONS}
\label{sec:conclusion}

Robots in changing environments need semantic-geometric perception without extensive annotations or costly retraining. We introduced \method, a few-shot model for joint semantic segmentation, depth estimation, and surface normal prediction that combines shared encoder-query representations, Hypersim pretraining, and LoRA-based adaptation. Experiments across five benchmarks demonstrate competitive multi-task performance with limited target supervision, including adaptation from 24 NYU images or 20 KITTI frames. The results show gains over frozen-DINOv2 baselines and performance comparable to fully supervised multi-task methods in key settings, supporting label-efficient semantic-geometric perception for robotics. On NYU Depth v2, \method achieves 24.36 FPS on an NVIDIA L40S GPU. Future work will explore continual adaptation, additional geometric tasks, and compact architectures for resource-constrained platforms.

\myparagraph{Acknowledgements}
This publication is part of the project PNRR-NGEU which has received funding from the MUR – DM 117/2023.

{
  \bibliographystyle{IEEEtran}
  \bibliography{IEEEabrv,main}

\begin{thebibliography}{10}
\providecommand{\url}[1]{#1}
\csname url@rmstyle\endcsname
\providecommand{\newblock}{\relax}
\providecommand{\bibinfo}[2]{#2}
\providecommand\BIBentrySTDinterwordspacing{\spaceskip=0pt\relax}
\providecommand\BIBentryALTinterwordstretchfactor{4}
\providecommand\BIBentryALTinterwordspacing{\spaceskip=\fontdimen2\font plus
\BIBentryALTinterwordstretchfactor\fontdimen3\font minus \fontdimen4\font\relax}
\providecommand\BIBforeignlanguage[2]{{%
\expandafter\ifx\csname l@#1\endcsname\relax
\typeout{** WARNING: IEEEtran.bst: No hyphenation pattern has been}%
\typeout{** loaded for the language `#1'. Using the pattern for}%
\typeout{** the default language instead.}%
\else
\language=\csname l@#1\endcsname
\fi
#2}}

\bibitem{taghavi2024swinmtl}
P.~Taghavi, R.~Langari, and G.~Pandey, ``{SwinMTL}: A shared architecture for simultaneous depth estimation and semantic segmentation from monocular camera images,'' in \emph{IROS}, 2024.

\bibitem{wang2025mtsam}
X.~Wang, Z.~Zhuang, F.~Ye, and Y.~Zhang, ``{MTSAM}: Multi-task fine-tuning for segment anything model,'' in \emph{ICLR}, 2025.

\bibitem{lopes2023densemtl}
I.~Lopes, T.-H. Vu, and R.~de~Charette, ``Densemtl: Cross-task attention mechanism for dense multi-task learning,'' in \emph{WACV}, 2023.

\bibitem{bhattacharjee2023vision}
D.~Bhattacharjee, S.~S{\"u}sstrunk, and M.~Salzmann, ``Vision transformer adapters for generalizable multitask learning,'' in \emph{ICCV}, 2023.

\bibitem{gao2019nddr}
Y.~Gao, J.~Ma, M.~Zhao, W.~Liu, and A.~L. Yuille, ``Nddr-cnn: Layerwise feature fusing in multi-task cnns by neural discriminative dimensionality reduction,'' in \emph{CVPR}, 2019.

\bibitem{misra2016cross}
I.~Misra, A.~Shrivastava, A.~Gupta, and M.~Hebert, ``Cross-stitch networks for multi-task learning,'' in \emph{CVPR}, 2016.

\bibitem{liu2019end}
S.~Liu, E.~Johns, and A.~J. Davison, ``End-to-end multi-task learning with attention,'' in \emph{CVPR}, 2019.

\bibitem{kerssies2025eomt}
T.~Kerssies, N.~Cavagnero, A.~Hermans, N.~Norouzi, G.~Averta, B.~Leibe, G.~Dubbelman, and D.~De~Geus, ``Your vit is secretly an image segmentation model,'' in \emph{CVPR}, 2025.

\bibitem{oquab2023dinov2}
M.~Oquab, T.~Darcet, T.~Moutakanni, H.~Vo, M.~Szafraniec, V.~Khalidov, P.~Fernandez, D.~Haziza, F.~Massa, A.~El-Nouby, \emph{et~al.}, ``Dinov2: Learning robust visual features without supervision,'' \emph{TMLR}, 2024.

\bibitem{yang2024depth}
L.~Yang, B.~Kang, Z.~Huang, X.~Xu, J.~Feng, and H.~Zhao, ``Depth anything: Unleashing the power of large-scale unlabeled data,'' in \emph{CVPR}, 2024.

\bibitem{yang2024depthv2}
------, ``Depth anything v2,'' \emph{NeurIPS}, 2024.

\bibitem{lin2025depth}
H.~Lin, S.~Chen, J.~Liew, D.~Y. Chen, Z.~Li, G.~Shi, J.~Feng, and B.~Kang, ``Depth anything 3: Recovering the visual space from any views,'' in \emph{ICLR}, 2026.

\bibitem{ke2024repurposing}
B.~Ke, A.~Obukhov, S.~Huang, N.~Metzger, R.~C. Daudt, and K.~Schindler, ``Repurposing diffusion-based image generators for monocular depth estimation,'' in \emph{CVPR}, 2024.

\bibitem{ye2022invpt}
H.~Ye and D.~Xu, ``Inverted pyramid multi-task transformer for dense scene understanding,'' in \emph{ECCV}, 2022.

\bibitem{ye2023taskprompter}
------, ``{TaskPrompter}: Spatial-channel multi-task prompting for dense scene understanding,'' in \emph{ICLR}, 2023.

\bibitem{Kirillov2023sam}
A.~Kirillov, E.~Mintun, N.~Ravi, H.~Mao, C.~Rolland, L.~Gustafson, T.~Xiao, S.~Whitehead, A.~C. Berg, W.-Y. Lo, \emph{et~al.}, ``Segment anything,'' in \emph{ICCV}, 2023.

\bibitem{cheng2021per}
B.~Cheng, A.~Schwing, and A.~Kirillov, ``Per-pixel classification is not all you need for semantic segmentation,'' \emph{NeurIPS}, 2021.

\bibitem{cheng2022masked}
B.~Cheng, I.~Misra, A.~G. Schwing, A.~Kirillov, and R.~Girdhar, ``Masked-attention mask transformer for universal image segmentation,'' in \emph{CVPR}, 2022.

\bibitem{rosi2024revenge}
G.~Rosi, C.~Cuttano, N.~Cavagnero, G.~Averta, and F.~Cermelli, ``The revenge of bisenet: Efficient multi-task image segmentation,'' in \emph{CVPR}, 2024.

\bibitem{cavagnero2024pem}
N.~Cavagnero, G.~Rosi, C.~Cuttano, F.~Pistilli, M.~Ciccone, G.~Averta, and F.~Cermelli, ``Pem: Prototype-based efficient maskformer for image segmentation,'' in \emph{CVPR}, 2024.

\bibitem{yang2024polymax}
X.~Yang, L.~Yuan, K.~Wilber, A.~Sharma, X.~Gu, S.~Qiao, S.~Debats, H.~Wang, H.~Adam, M.~Sirotenko, \emph{et~al.}, ``{PolyMaX}: General dense prediction with mask transformer,'' in \emph{WACV}, 2024.

\bibitem{hu2024metric3dv2}
M.~Hu, W.~Yin, C.~Zhang, Z.~Cai, X.~Long, H.~Chen, K.~Wang, G.~Yu, C.~Shen, and S.~Shen, ``Metric3d v2: A versatile monocular geometric foundation model for zero-shot metric depth and surface normal estimation,'' \emph{TPAMI}, 2024.

\bibitem{eftekhar2021omnidata}
A.~Eftekhar, A.~Sax, J.~Malik, and A.~Zamir, ``Omnidata: A scalable pipeline for making multi-task mid-level vision datasets from 3d scans,'' in \emph{ICCV}, 2021.

\bibitem{roberts2021hypersim}
M.~Roberts, J.~Ramapuram, A.~Ranjan, A.~Kumar, M.~Bautista, N.~Paczan, R.~Webb, and J.~Susskind, ``Hypersim: A photorealistic synthetic dataset for holistic indoor scene understanding,'' in \emph{ICCV}, 2021.

\bibitem{wang2019panet}
K.~Wang, J.~H. Liew, Y.~Zou, D.~Zhou, and J.~Feng, ``Few-shot image semantic segmentation with prototype alignment,'' in \emph{ICCV}, 2019.

\bibitem{min2021hsnet}
J.~Min, D.~Kang, and M.~Cho, ``Hypercorrelation squeeze for few-shot segmentation,'' in \emph{ICCV}, 2021.

\bibitem{godard2019monodepth2}
C.~Godard, O.~Mac~Aodha, M.~Firman, and G.~J. Brostow, ``Digging into self-supervised monocular depth estimation,'' in \emph{ICCV}, 2019.

\bibitem{zamir2018taskonomy}
A.~R. Zamir, A.~Sax, W.~Shen, L.~J. Guibas, J.~Malik, and S.~Savarese, ``Taskonomy: Disentangling task transfer learning,'' in \emph{CVPR}, 2018.

\bibitem{kim2023vtm}
D.~Kim, J.~Kim, S.~Cho, C.~Luo, and S.~Hong, ``Universal few-shot learning of dense prediction tasks with visual token matching,'' \emph{preprint arXiv:2303.14969}, 2023.

\bibitem{jia2022visual}
M.~Jia, L.~Tang, B.-C. Chen, C.~Cardie, S.~Belongie, B.~Hariharan, and S.-N. Lim, ``Visual prompt tuning,'' in \emph{ECCV}, 2022.

\bibitem{chen2022adaptformer}
S.~Chen, C.~Ge, Z.~Tong, J.~Wang, Y.~Song, J.~Wang, and P.~Luo, ``Adaptformer: Adapting vision transformers for scalable visual recognition,'' \emph{NeurIPS}, 2022.

\bibitem{hu2022lora}
E.~J. Hu, Y.~Shen, P.~Wallis, Z.~Allen-Zhu, Y.~Li, S.~Wang, L.~Wang, and W.~Chen, ``{LoRA}: Low-rank adaptation of large language models,'' in \emph{ICLR}, 2022.

\bibitem{agiza2024mtlora}
A.~Agiza, M.~Neseem, and S.~Reda, ``Mtlora: Low-rank adaptation approach for efficient multi-task learning,'' in \emph{CVPR}, 2024.

\bibitem{eigen2014depth}
D.~Eigen, C.~Puhrsch, and R.~Fergus, ``Depth map prediction from a single image using a multi-scale deep network,'' \emph{NeurIPS}, 2014.

\bibitem{radford2021clip}
A.~Radford, J.~W. Kim, C.~Hallacy, A.~Ramesh, G.~Goh, S.~Agarwal, G.~Sastry, A.~Askell, P.~Mishkin, J.~Clark, \emph{et~al.}, ``Learning transferable visual models from natural language supervision,'' in \emph{ICML}, 2021.

\bibitem{silberman2012indoor}
N.~Silberman, D.~Hoiem, P.~Kohli, and R.~Fergus, ``Indoor segmentation and support inference from {RGBD} images,'' in \emph{ECCV}, 2012.

\bibitem{cordts2016cityscapes}
M.~Cordts, M.~Omran, S.~Ramos, T.~Rehfeld, M.~Enzweiler, R.~Benenson, U.~Franke, S.~Roth, and B.~Schiele, ``The cityscapes dataset for semantic urban scene understanding,'' in \emph{CVPR}, 2016.

\bibitem{vasiljevic2019diode}
I.~Vasiljevic, N.~Kolkin, S.~Zhang, R.~Luo, H.~Wang, F.~Z. Dai, A.~F. Daniele, M.~Mostajabi, S.~Basart, M.~R. Walter, and G.~Shakhnarovich, ``{DIODE}: A dense indoor and outdoor {DEpth} dataset,'' \emph{preprint arXiv:1908.00463}, 2019.

\bibitem{cabon2020virtual}
Y.~Cabon, N.~Murray, and M.~Humenberger, ``Virtual kitti 2,'' \emph{preprint arXiv:2001.10773}, 2020.

\bibitem{geiger2013kitti}
A.~Geiger, P.~Lenz, C.~Stiller, and J.~Nie{\ss}ner, ``Vision meets robotics: The kitti dataset,'' \emph{IJRR}, 2013.

\bibitem{wang2023multilora}
Y.~Wang, Y.~Lin, X.~Zeng, and G.~Zhang, ``{MultiLoRA}: Democratizing {LoRA} for better multi-task learning,'' \emph{preprint arXiv:2311.11501}, 2023.

\end{thebibliography}
}

\newpage

\vfill

\end{document}